\documentclass[10pt,twocolumn,letterpaper]{article}

\usepackage{wacv}              

\definecolor{wacvblue}{rgb}{0.21,0.49,0.74}
\usepackage[pagebackref,breaklinks,colorlinks,allcolors=wacvblue]{hyperref}
\usepackage{subcaption}
\usepackage{multirow}
\usepackage{tcolorbox}
\usepackage[accsupp]{axessibility} 

\usepackage{amssymb}
\usepackage{pifont}

\newcommand{\cmark}{\checkmark}
\newcommand{\xmark}{\ding{55}}

\def\wacvPaperID{671} 
\def\confName{WACV}
\def\confYear{2027}

\title{Boundary and Fixture Guided Floorplan Refinement\\for 3D Indoor Reconstruction}

\author{
Seunghan Paek\thanks{Equal contributions.}  \quad 
Sung Rok Kwon$^*$ \quad 
Juyong Jeong$^*$ \quad 
Jong-Il Park\thanks{Corresponding author.}\\
Hanyang University\\
{\tt\small {\{hameli, ksr9458, tap47492, jipark\}}@hanyang.ac.kr}
}

\begin{document}
\maketitle
\begin{abstract}

Reconstructing compact and editable 3D indoor models from multi-view RGB images remains challenging because noisy and incomplete scene geometry often leads to missing rooms and incorrectly merged regions. This paper presents a floorplan-mediated reconstruction framework that refines an initial vectorized layout using architectural openings and interior fixtures as complementary structural evidence. Fixture-guided room proposal uses the spatial extents of furnishings outside the predicted layout to recover omitted rooms, while opening-guided region partitioning introduces wall separators to divide incorrectly merged regions. The resulting floorplan explicitly represents architectural structures and fixtures, enabling direct conversion into a compact and editable 3D model. Experiments on the HouseLayout3D benchmark demonstrate improved 3D structural accuracy over representative baselines using only RGB observations. Further evaluation shows that the refinement mitigates the degradation caused by RGB-derived geometry. Component-wise ablations confirm that both refinement stages independently improve floorplan accuracy, with their combination achieving the highest F1 scores.
\end{abstract}  
\section{Introduction}
\label{section:intro}

Many downstream applications of indoor scene reconstruction, including virtual staging, VR/XR authoring, and physics-based simulation, do not require the dense geometry produced by modern reconstruction methods~\cite{sun_neuralrecon_2021, wang_vggt_2025}. Instead, they require structurally simplified models in which walls, doors, and furniture are represented as distinct, editable elements rather than noisy collections of surface samples. Vectorized floorplans provide a natural intermediate representation: they describe architectural structures and interior objects as parametric primitives that, with height information, can be converted directly into compact and editable 3D models. Recovering such a floorplan from observations of a real indoor scene, however, remains challenging.

The difficulty arises from the gap between reconstructed geometry and the structural representation required for indoor modeling. Point clouds recovered from multi-view RGB observations~\cite{lin_depth_2025} are often noisy near planar surfaces and incomplete in textureless or occluded regions. In particular, furniture occludes architectural walls, while wall intersections with floors and ceilings are rarely observed completely. These limitations are not specific to a particular reconstruction method. More importantly, local geometric errors can become topological errors: rooms may be omitted when their surrounding walls are not recovered, or adjacent rooms may be incorrectly merged when their separating walls are missing. Such structural errors cannot always be resolved from reconstructed wall geometry alone.

However, indoor scenes contain structural evidence beyond the observed wall surfaces. Architectural openings, such as doors and windows, indicate the position and orientation of the walls to which they belong, providing potential separators even when surrounding wall geometry is incomplete. Interior fixtures offer complementary evidence: their spatial extents indicate occupied room regions that may be absent from the reconstructed layout. Although existing methods predict openings and objects as part of floorplan reconstruction~\cite{ferrari_floornet_2018,yue_connecting_2023}, these entities are typically treated as output elements rather than geometric evidence for correcting the layout itself. We instead exploit openings and fixtures as structural cues to recover spatial relationships that wall geometry alone cannot reliably establish.

Building on this observation, we propose a boundary- and fixture-guided floorplan refinement method. Given multi-view RGB observations, pretrained geometry reconstruction~\cite{lin_depth_2025}, open-vocabulary segmentation~\cite{carion2025sam3segmentconcepts}, and floorplan reconstruction~\cite{liu_cage_2025} modules provide scene geometry, localized openings and fixtures, and an initial vectorized layout without retraining. Our technical contribution lies in the subsequent refinement rather than these upstream prediction modules. Fixture-guided room proposals recover regions omitted from the initial layout using the extents of uncovered furnishings, while opening-guided partitioning separates incorrectly merged rooms using opening-derived wall separators. The refined floorplan explicitly represents walls, openings, and fixtures, enabling direct conversion into a compact and editable 3D model.

We evaluate our method on the real-world HouseLayout3D benchmark~\cite{bieri_houselayout3d_2025}. Our method improves 3D structural accuracy over representative point-cloud-based and RGB-assisted baselines, while controlled experiments demonstrate its ability to mitigate degradation from RGB-derived geometry. Component-wise ablations further validate the individual contributions of both refinement stages. Our contributions are summarized as follows:

\begin{itemize}
\item We formulate floorplan recovery using two complementary forms of structural evidence: architectural openings as boundary cues and fixture extents as indicators of occupied room regions, beyond reconstructed wall geometry alone.
\item We introduce a refinement method that proposes missing rooms from fixture extents and partitions incorrectly merged regions using opening-derived wall separators.
\item We demonstrate improved 3D structural accuracy on real indoor scenes and validate the effectiveness of both refinement components through controlled experiments and ablations.
\end{itemize}

\section{Related Work}
\label{sec:related_work}

\subsection{Floorplan Reconstruction from Observations}

Floorplan reconstruction has evolved from multimodal geometric reasoning to structured polygon prediction. FloorNet~\cite{ferrari_floornet_2018} combines 3D points, top-down representations, and RGB observations, while subsequent methods employ room-wise shortest-path optimization, room-level queries, implicit representations, and continuity-aware edges~\cite{chen_floor-sp_2019,yue_connecting_2023,xu_fri-net_2024,liu_cage_2025}. We adopt CAGE~\cite{liu_cage_2025} to generate the initial vectorized layout for our refinement.

Other approaches reconstruct floorplans directly from images. PanoFloor~\cite{pintore_panofloor_2025} and NadirFloorNet~\cite{pintore_nadirfloornet_2025} reconstruct multi-room layouts from registered panoramic images. BADGR~\cite{li_badgr_2025} addresses sparse wide-baseline RGB panoramas by jointly refining camera poses and wall layouts using predicted floor boundaries and diffusion-conditioned bundle adjustment. For imperfect 3D geometry, FloorUSG~\cite{han_floorusg_2023} combines image-inferred plane instances with 3D plane primitives to improve structural reconstruction. Our method instead leverages localized architectural openings and fixture extents as complementary evidence to correct missing and incorrectly merged rooms in an initial layout.

Openings and interior objects are also represented in existing methods, primarily as reconstructed content. FloorNet predicts object icons~\cite{ferrari_floornet_2018}, RoomFormer extends polygon prediction to doors and windows~\cite{yue_connecting_2023}, and SceneScript represents layouts and objects in a unified command sequence~\cite{avetisyan_scenescript_2024}. Floor-SP prioritizes wall reconstruction before incorporating openings and icons~\cite{chen_floor-sp_2019}. Similarly, structural inference often emphasizes architectural surfaces, through wall-region extraction~\cite{xu_fri-net_2024}, structural plane prediction~\cite{huang_plane-dust3r_2025}, or annotations that exclude furniture and other occluders~\cite{bieri_houselayout3d_2025}. Furniture has also been used as a structural cue in raster floorplan parsing~\cite{wen_floor_2025}, but this setting starts from an existing drawing. In contrast, we recover openings and fixtures from scene observations and use their spatial extents to propose missing rooms and partition incorrectly merged regions.

\subsection{Room Layout Estimation}

Room layout estimation represents indoor spaces through their bounding surfaces, closely relating to plane-based scene reconstruction, where planar regions are detected and integrated into compact geometric models~\cite{xie_planarrecon_2022,watson_airplanes_2024}. Although such representations are compact, incomplete observations, occlusions, and restrictive geometric assumptions can limit structural accuracy. Subsequent methods extend layout estimation to non-cuboid rooms, panoramic and multi-view settings, unified formulations, and structured scene descriptions~\cite{yang_learning_2022,rozumnyi_estimating_2023,su_gpr-net_2023,lee_ulayout_2025,avetisyan_scenescript_2024}. Recent work also predicts structural planes from unposed images~\cite{huang_plane-dust3r_2025}, while benchmarks extend evaluation to real building-scale scenes~\cite{bieri_houselayout3d_2025}.

While many methods estimate rooms independently, PolyLayout~\cite{hanning2026polylayout} jointly optimizes Manhattan room polygons using learned feature-based objectives and iterative wall split-and-merge operations. It exploits shared building structure across rooms but relies on architectural surface observations and Manhattan parameterization. Our method instead refines an initial vectorized layout using explicitly localized openings and fixture extents, without imposing a global Manhattan frame.

\subsection{Floorplan Representations for 3D Authoring}

A separate line of work converts existing floorplans into usable 3D representations. Raster-to-vector approaches recover walls, doors, and windows from floorplan drawings and extrude them into editable 3D models~\cite{liu_raster--vector_2017,zeng_deep_2019,lv_residential_2021}, while generative methods synthesize 3D scenes conditioned on floorplans~\cite{chen_housecrafter_2025}. These approaches assume an available floorplan, whereas reconstructing an existing indoor scene requires recovering its layout from real observations. Our method bridges these settings by refining an observation-derived floorplan into an explicit structural representation that supports direct 3D extrusion and subsequent editing.
\section{Method}
\label{sec:method}

\begin{figure*}[ht]
    \centering
    \includegraphics[width=\textwidth]{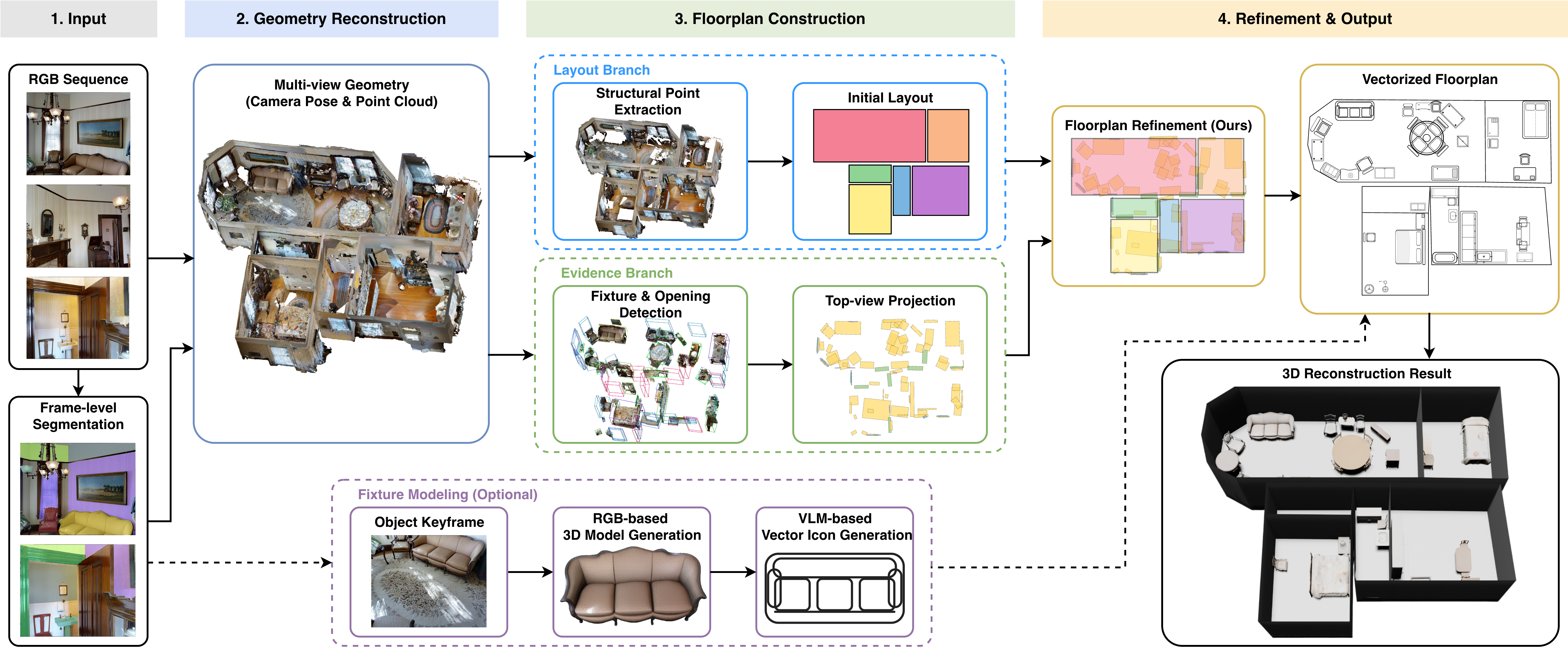}
    \caption{System overview of the proposed pipeline. From a multi-view RGB sequence, pretrained components provide scene geometry, detected fixtures and openings, and an initial vectorized layout. Our refinement then operates on this layout in two stages: fixture evidence proposes rooms that the network never recovered, and opening evidence partitions predicted regions that merge several rooms into one. The refined floorplan carries explicit geometry for walls, openings, and fixtures alike, and is directly extruded into a 3D model.}
    \label{fig:overview}
\end{figure*}

Given a multi-view RGB sequence, we first obtain scene geometry, detected fixtures and openings, and an initial vectorized layout using pretrained components (\cref{subsec:input_prep}). Our contribution is the refinement that follows: after formalizing the problem and the two forms of evidence it consumes (\cref{subsec:problem_setup}), we propose rooms the initial layout never predicted (\cref{subsec:room_proposal}) and partition regions that merge several rooms into one (\cref{subsec:region_partition}), then convert the result into a 3D model (\cref{subsec:3d_generation}). The overall pipeline is illustrated in \cref{fig:overview}.

\subsection{Input Preparation}
\label{subsec:input_prep}

Our refinement requires fixtures and structural openings to be localized
within a single prediction, and closed-vocabulary models rarely cover
door frames and windows reliably. We therefore adopt an open-vocabulary
segmentation model~\cite{carion2025sam3segmentconcepts} with a unified
text prompt listing both groups, and recover camera poses and a
metric-scale dense point cloud with a recent multi-view geometry
method~\cite{lin_depth_2025}.

Per-view masks are back-projected into the point cloud and clustered in 3D to associate observations of the same instance across views. Each resulting cluster is summarized as a gravity-aligned 3D oriented bounding box, a compact proxy robust to the partial coverage of RGB-derived point clouds. The remaining points, together with those belonging to structural openings, form the \emph{structural points}, which we render into the top-down density-and-height representation expected by a pretrained floorplan reconstruction network~\cite{liu_cage_2025}; its output serves as the initial layout for the proposed refinement in \cref{subsec:room_proposal} and \cref{subsec:region_partition}.

\subsection{Problem Setup}
\label{subsec:problem_setup}

All reasoning takes place on the \emph{floorplan plane}, the horizontal
plane obtained by projecting the gravity-aligned scene along the gravity
axis. Let $\mathcal{P}=\{P_i\}$ be the room polygons produced in
\cref{subsec:input_prep} and $\Pi=\bigcup_i P_i$ the occupied region. We write $\mathcal{E}(\mathcal{P})$ for the set of all polygon edges, $c(\cdot)$ for a centroid, $d(\cdot,\cdot)$ for Euclidean point-to-set distance, and $A \oplus B_r$ for the dilation of a set $A$ by a disc of radius $r$.

Our refinement consumes two forms of evidence, both recovered as
oriented bounding boxes in \cref{subsec:input_prep}: \textbf{fixture
evidence} $\mathcal{F}$, the floorplan-plane footprints of interior
furnishings, and \textbf{boundary evidence} $\mathcal{O}$, the
footprints of structural openings. They address complementary failure
modes of $\mathcal{P}$. A room whose surrounding walls are heavily
occluded or sparsely sampled may never be predicted at all, and no
amount of boundary reasoning recovers a region absent from the layout;
\cref{subsec:room_proposal} addresses this with $\mathcal{F}$, producing
an augmented layout $\mathcal{P}^{+}$. A predicted region may also merge
several rooms into one, because the wall separating them left too little
evidence to be reconstructed; \cref{subsec:region_partition} addresses
this with $\mathcal{O}$.

We state the scope of the second stage precisely, since it determines what our method does and does not claim. Opening evidence introduces new interior boundaries between sub-regions but does not displace the outer boundary of a predicted region: the partition preserves the union $\bigcup \mathcal{P}^{+}$ exactly, up to simplification and the removal of regions below a minimum area. The opening-guided stage \emph{repartitions} the augmented occupied region rather than changing its outer boundary.

\subsection{Fixture-Guided Room Proposal}
\label{subsec:room_proposal}

When a room is missing from the layout but contains detected
furnishings, those fixtures provide evidence for the region it occupies.
We group furnishings that lie outside every predicted room and fit an axis-consistent rectangle to each group, placed in free space.

A fixture counts as uncovered when its centroid lies outside the occupied region by a margin,
\begin{equation}
    \mathcal{U}=\big\{\, f\in\mathcal{F} \;:\; d\big(c(f),\Pi\big)\ge\tau_{\mathrm{in}} \,\big\},
\end{equation}
which suppresses fixtures that merely straddle a predicted wall, so that
ordinary boundary inaccuracy is not mistaken for a missing room. The
uncovered fixtures are then grouped into the connected components
$\{R_k\}$ of a proximity graph that links two fixtures whenever their
centroids lie within $\varepsilon$. Because grouping is an equivalence
relation rather than a greedy sweep, every fixture belongs to exactly one
group and the proposals are independent of enumeration order.

Plausible indoor layouts share wall directions across adjacent rooms, so
a missing room is likely to align with a wall of a recovered one. Each group therefore inherits its frame from the edge of $\mathcal{E}(\mathcal{P})$ nearest to its mean centroid $c_k$, provided that edge lies within a radius $\rho$: we set $u_k$ to that edge's direction and $n_k=u_k^{\perp}$. The
edge contributes only its direction; it is not a side of the resulting
rectangle and does not anchor its position, so the local wall frame
propagates to the proposal without imposing a global Manhattan
assumption. Groups farther than $\rho$ from any edge fall back to the minimum-area rectangle of their own fixtures. The proposal $Q_k$ is otherwise
the axis-aligned extent of the group's own vertices in the frame
$(u_k,n_k)$, widened on all four sides by a clearance $m$ approximating the space between furniture and enclosing walls. No iterative growth is performed.

Finally, the proposal is restricted to free space,
\begin{equation}
    Q_{k}\ \leftarrow\ Q_{k}\setminus\big(\Pi\oplus B_{\delta}\big),
\end{equation}
leaving a gap of $\delta$ from every existing room, on the order of an
interior partition thickness. This clipping enforces non-overlap with the
predicted layout by construction; proposals left with insufficient area
are rejected afterwards. Each connected component of the clipped rectangle is simplified and accepted if its area is at least $A_{\mathrm{prop}}$, and the accepted proposals join $\mathcal{P}$ to form $\mathcal{P}^{+}$. Proposals from different groups are not clipped against one another and may overlap, which the labeling rule of \cref{subsec:region_partition} resolves deterministically.

\subsection{Opening-Guided Region Partition}
\label{subsec:region_partition}

\begin{figure*}[ht]
    \centering
    \includegraphics[width=\textwidth]{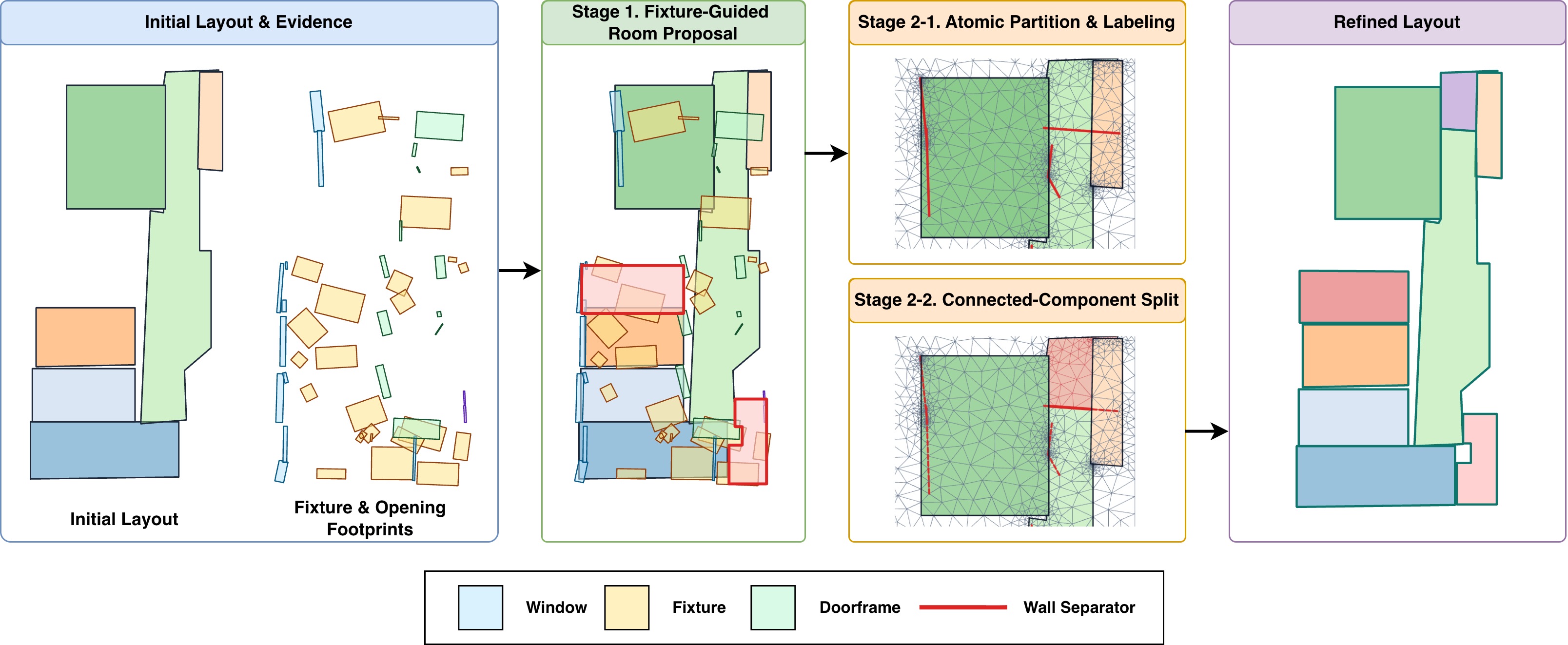}
    \caption{Boundary and fixture guided refinement. Fixtures left uncovered by the initial layout are grouped into room proposals (Stage~1). Opening centerlines are then extended along their own direction and merged into wall separators, which are supplied together with the current polygon edges to a constrained Delaunay triangulation (Stage~2-1). Triangles are labeled by the region containing them, grouped into connected components using only non-wall adjacency (Stage~2-2), and merged back into refined room polygons whose interior boundaries lie on the observed opening positions.}
    \label{fig:partition}
\end{figure*}

A door or window sits on a wall. Its centerline therefore samples that
wall's position and direction, and the wall continues past the opening in
the same direction. We turn this observation into a partition of each
predicted region.

\paragraph{Separators from opening evidence.}
For each opening in $\mathcal{O}$ we take the segment joining the
midpoints of the two short edges of its footprint. A raw centerline spans only the opening itself, far too short to separate two rooms. We therefore extend each segment by $\lambda$ at both ends along its own direction and merge collinear segments, so that several openings on one wall become a single separator
spanning the gaps between them. We denote the resulting separator set
$\tilde{\mathcal{C}}$.

The extension length $\lambda$ encodes a modeling assumption rather than a tolerance, specifying how far an opening-derived separator is extended as a straight wall. We use $\lambda = 1.75$\,m across all scenes.

\paragraph{Atomic partition and labeling.}
The separators, every edge of every polygon in $\mathcal{P}^{+}$, and a
padded bounding box form a planar straight-line graph. All segments are first noded so that every pairwise intersection becomes a shared vertex, which the triangulator requires. A constrained Delaunay triangulation $\mathcal{T}$ of
this graph partitions the plane into atomic triangles, with every input
segment represented by a chain of constrained edges of $\mathcal{T}$.
Each triangle takes the label of the region containing its representative
point, or background when it lies in no region; where regions overlap,
the smallest containing region wins, so a region nested inside another
still receives its own triangles instead of being silently absorbed.

\paragraph{Wall edges and splitting.}
An edge $e$ of the triangulation is a \emph{wall edge} when it is nearly
parallel to some separator $w\in\tilde{\mathcal{C}}$, lies close to that
separator's supporting line, and overlaps it substantially in projection.
Writing $w_0$ for an endpoint of $w$, $\hat{e}$ and $\hat{w}$ for the unit directions of $e$ and $w$, and $\mathrm{proj}_{w}(e)$ for the interval spanned by the endpoints of $e$ projected onto the axis of $w$ with origin $w_0$, the three conditions are
\begin{equation}
\begin{aligned}
    \text{(i)}\ \ & \sin\angle(\hat{e},\hat{w}) \le \sin\theta_{w}, \\
    \text{(ii)}\ \ & \big|\langle\, \mathrm{mid}(e)-w_{0},\ \hat{w}^{\perp} \,\rangle\big| \le d_{w}, \\
    \text{(iii)}\ \ & \big|\mathrm{proj}_{w}(e)\cap[0,|w|]\big| \ge \sigma\,\min(|e|,|w|).
\end{aligned}
\end{equation}
Condition (ii) measures distance to the infinite line through $w$, while condition (iii) requires the edge to overlap the separator's own extent, so an edge lying far beyond its ends is rejected.

Within each label, triangles are grouped into connected components using
only non-wall adjacency, so a region splits exactly when wall edges cut
it clean through; a separator that stops short leaves a path around its
endpoint and no split occurs. For each label $k$ with components $\{G^{k}_{1},\dots,G^{k}_{m_{k}}\}$, the largest component retains label $k$ and every other component of area at least $A_{\mathrm{split}}$ receives a fresh label. A component below that area is merged into the labeled component with which it shares the longest total edge length, measured over the triangulation edges the two have in common; a component with no labeled neighbor keeps its own label.

Triangles are finally unioned per label, and each resulting polygon is
simplified and discarded if its area falls below $A_{\mathrm{out}}$. The
output is a set of clean vectorized room polygons whose interior
boundaries lie on the observed opening positions.

\subsection{3D Model Generation}
\label{subsec:3d_generation}

The refined room polygons, together with the opening and fixture boxes recovered in \cref{subsec:input_prep}, carry explicit 2D geometry, and wall heights are read from the RGB-derived geometry, so the layout converts into a 3D model by direct extrusion with no further fitting. Openings are realized as wall segments with an aperture at the position, width, and vertical extent of their detected boxes, and fixtures are instantiated at the position and orientation of their footprints. Every element of the result is a parametric primitive rather than a surface sample, so a wall can be moved, an opening resized, or a fixture replaced without re-running any stage of the pipeline. Optionally, an image-to-3D model~\cite{team_sam_2025} reconstructs per-fixture geometry, which also supports vector icon generation for the floorplan. This optional visualization step does not affect quantitative results.
\section{Experimental Results}
\label{sec:experiments}

\subsection{Experiment Setup}
\label{subsec:setup}

\subsubsection{Implementation Details}
\label{subsubsec:impl}
All experiments are conducted using PyTorch on an NVIDIA RTX PRO 6000 GPU, without additional training. Scene geometry is recovered using the DA3-\textsc{Nested-Giant-Large} checkpoint~\cite{lin_depth_2025}, whose metric-scale output supports thresholds in metres. The floorplan backbone uses the Structured3D checkpoint~\cite{Structured3D}, and the segmentation prompt enumerates structural elements and common furnishing categories. All learned components contributing to the quantitative results use publicly available pretrained models; optional icon generation in \cref{subsec:3d_generation} uses GPT-5~\cite{singh_openai_2025}.

We reconstruct one floorplan per building level, using benchmark level partitions only to group input views without accessing structural annotations. All metric parameters are fixed across scenes: fixtures are grouped within $\varepsilon = 1.5$\,m, proposals are widened by $m = 0.5$\,m, opening centerlines are extended by $\lambda = 1.75$\,m per side, and components must exceed $A_{\mathrm{split}} = 2.0$\,m$^2$ to form separate rooms. A sensitivity analysis of $\lambda$ shows that shorter extensions may leave rooms merged, whereas longer extensions can cause over-partitioning.

\subsubsection{Dataset and Ground Truth}
\label{subsubsec:datasets}

\begin{figure}[ht]
    \centering
    \begin{subfigure}{0.48\linewidth}
        \centering
        \includegraphics[width=\linewidth]{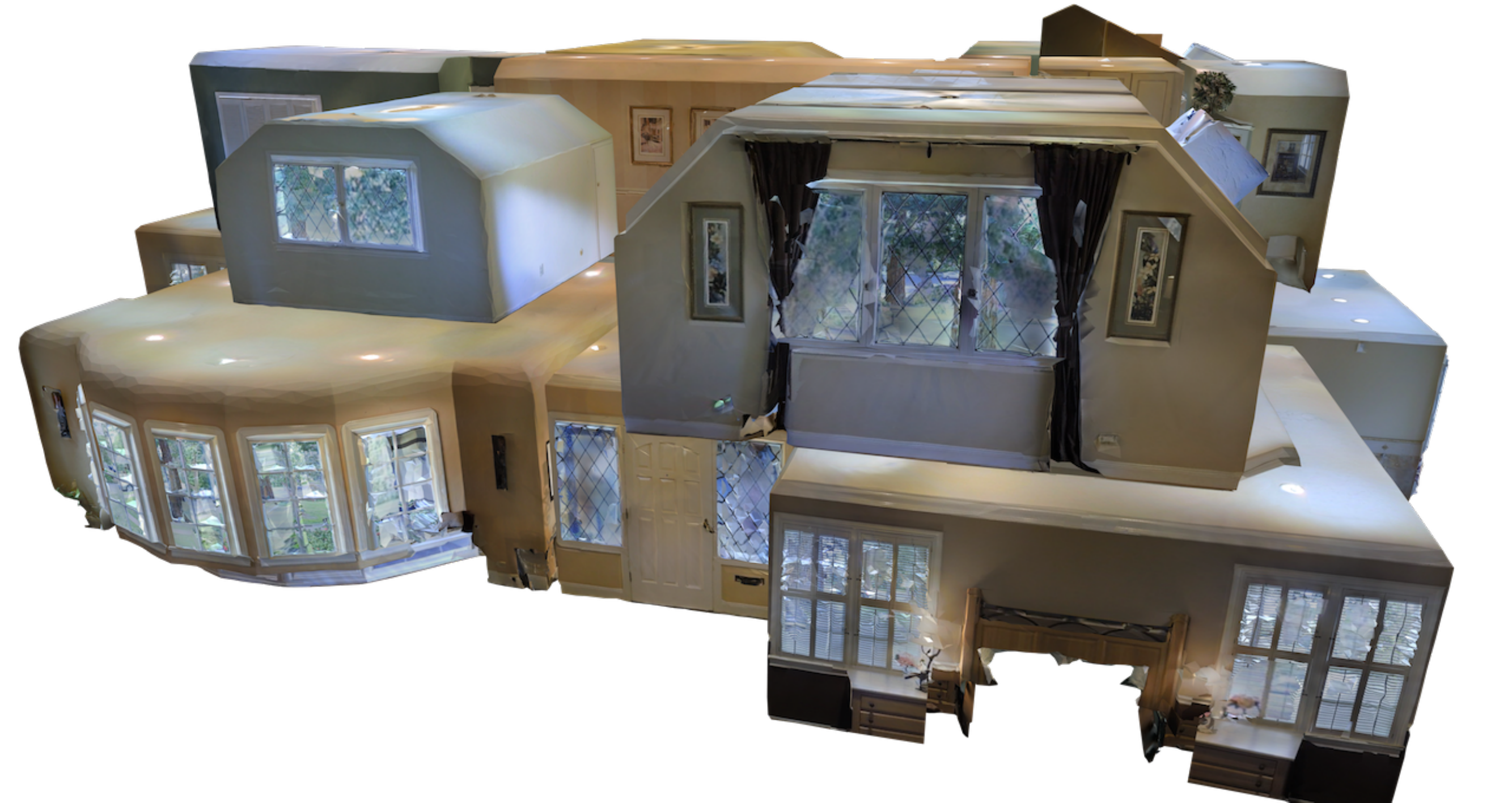}
        \caption{Matterport3D scene}
    \end{subfigure}
    \hfill
    \begin{subfigure}{0.48\linewidth}
        \centering
        \includegraphics[width=\linewidth]{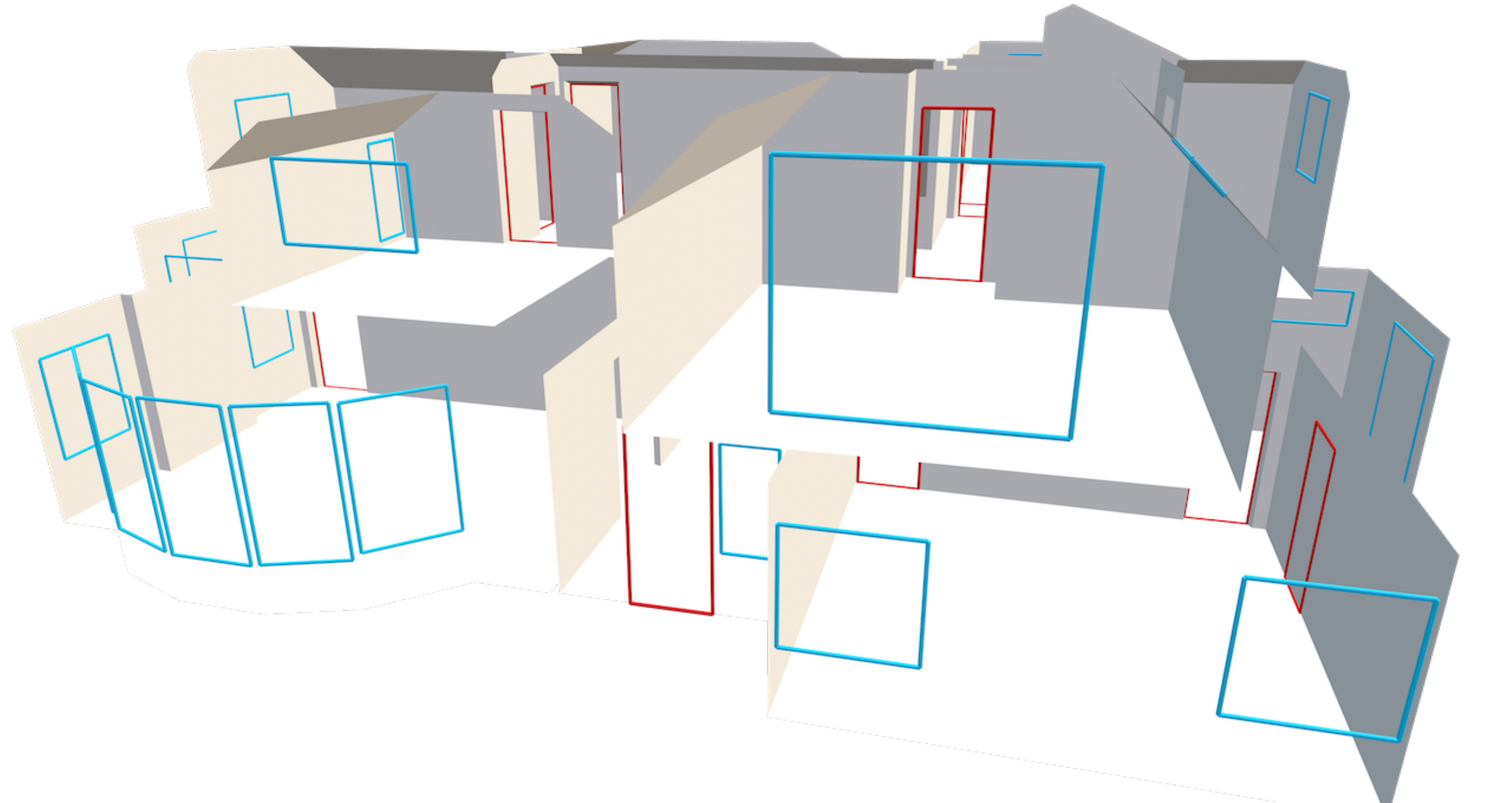}
        \caption{HouseLayout3D annotations}
    \end{subfigure}

    \vspace{0.5em}

    \begin{subfigure}{0.9\linewidth}
        \centering
        \includegraphics[width=\linewidth]{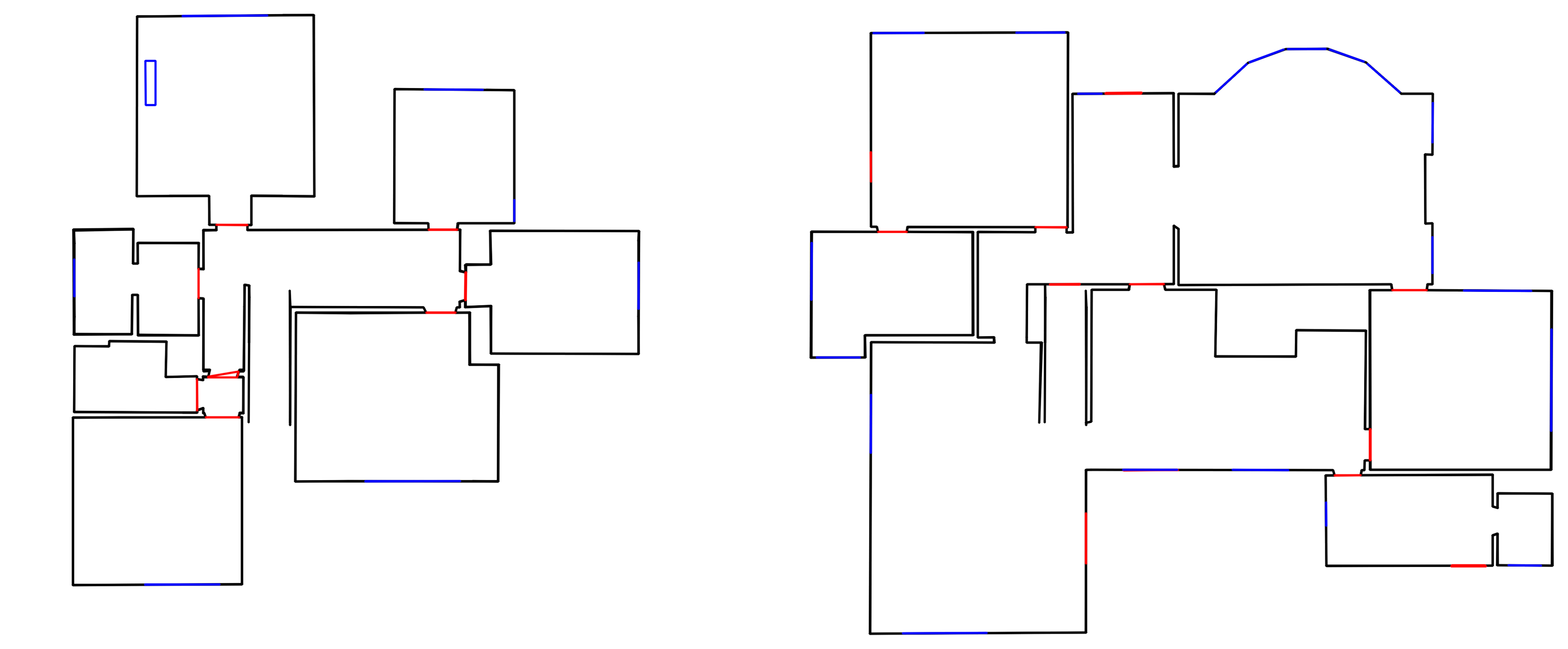}
        \caption{Derived 2D floorplan reference (left: Level 0, right: Level 1)}
    \end{subfigure}

    \caption{Evaluation data. The benchmark provides 3D structural
    annotations for real indoor scenes; the 2D reference in (c), used
    only for the controlled comparison of
    \cref{subsec:refinement_eval}, is extracted from them by rule.
    Colors in (c) denote walls (black), doors (red), and windows (blue).}
    \label{fig:dataset}
\end{figure}

We evaluate on HouseLayout3D~\cite{bieri_houselayout3d_2025}, a real-world benchmark derived from Matterport3D~\cite{chang_matterport3d_2017}, providing cuboid-level structural annotations for 16 buildings spanning 33 levels. We select this benchmark to evaluate floorplan refinement under imperfect geometry reconstructed from real RGB observations, while retaining 3D structural ground truth for quantitative comparison. Only RGB views are used for reconstruction; depth measurements and structural annotations are excluded.

The main comparison in \cref{subsec:comparison} uses the benchmark's original 3D structural annotations. For the controlled analysis in \cref{subsec:refinement_eval}, we derive a 2D vectorized reference from the same cuboid annotations by rule, representing architectural primitives as colored line segments (\cref{fig:dataset}c). Both references are used exclusively for evaluation.

\subsubsection{Evaluation Metrics}
\label{subsubsec:metrics}

For the main comparison, we follow the entity-based F1 evaluation of HouseLayout3D~\cite{bieri_houselayout3d_2025}. Doors and windows are matched using distances between corresponding rectangle corners, while structural polygons are evaluated using a polygon-surface Hausdorff distance. The Structures category includes walls, floors, and ceilings. We report $\mathrm{F1}@0.5$\,m and the average over $\tau \in \{0.1, 0.2, \ldots, 1.0\}$\,m, applying the same evaluation criteria to all methods. Results are reported as the mean and standard deviation of per-floor F1.

The 2D projected variant follows the same evaluation framework while excluding the vertical distance component.

For the controlled refinement analysis in \cref{subsec:refinement_eval}, we adopt the room, corner, and angle evaluation framework used in prior floorplan reconstruction methods~\cite{yue_connecting_2023,xu_fri-net_2024,liu_cage_2025}, adapting it to the metric-scale 2D reference derived from HouseLayout3D. We report $\mathrm{F1}@0.1$\,m for rooms and corners and $\mathrm{F1}@5^\circ$ for angles, using the same evaluation settings across all methods.

\subsection{Comparison with Prior Work}
\label{subsec:comparison}

We compare with RoomFormer~\cite{yue_connecting_2023}, SceneScript~\cite{avetisyan_scenescript_2024}, and the HouseLayout3D baseline, following the protocol described in \cref{subsubsec:metrics}. Since our method outputs one floorplan per level, we report per-floor metrics.

\begin{table*}
    \caption{Quantitative comparison on the HouseLayout3D benchmark. All
    metrics are reported as the mean and standard deviation of per-floor
    F1. 3D F1 is the metric for cross-method comparison. The 2D Projected row applies the same protocol with only the in-plane distance component, and is reported as a reference for the horizontal accuracy that our refinement is responsible for.}
  \label{tab:quantitative_our_dataset}
  \resizebox{\textwidth}{!}{%
  \begin{tabular}{llcccccc}
    \toprule
    \multirow{2}{*}{Method} & \multirow{2}{*}{Input} & \multicolumn{2}{c}{Structures} & \multicolumn{2}{c}{Doors} & \multicolumn{2}{c}{Windows}\\
    \cmidrule(lr){3-4} \cmidrule(lr){5-6} \cmidrule(lr){7-8}
     & & F1@0.5 & Avg F1 & F1@0.5 & Avg F1 & F1@0.5 & Avg F1 \\
    \midrule
    RoomFormer~\cite{yue_connecting_2023} (per floor) & Point Cloud
      & $0.24_{\pm 0.06}$ & $0.22_{\pm 0.06}$
      & $0.23_{\pm 0.10}$ & $0.20_{\pm 0.09}$
      & $0.07_{\pm 0.06}$ & $0.07_{\pm 0.04}$ \\
    RoomFormer~\cite{yue_connecting_2023} (per room) & Point Cloud
      & $0.18_{\pm 0.14}$ & $0.16_{\pm 0.12}$
      & $0.18_{\pm 0.14}$ & $0.16_{\pm 0.12}$
      & $0.08_{\pm 0.08}$ & $0.09_{\pm 0.07}$ \\
    SceneScript~\cite{avetisyan_scenescript_2024} (per floor) & Point Cloud + RGB
      & $0.28_{\pm 0.11}$ & $0.26_{\pm 0.08}$
      & $0.23_{\pm 0.26}$ & $0.20_{\pm 0.23}$
      & $0.16_{\pm 0.18}$ & $0.15_{\pm 0.17}$ \\
    SceneScript~\cite{avetisyan_scenescript_2024} (per room) & Point Cloud + RGB
      & $0.23_{\pm 0.12}$ & $0.21_{\pm 0.11}$
      & $0.31_{\pm 0.26}$ & $0.28_{\pm 0.23}$
      & $0.11_{\pm 0.11}$ & $0.10_{\pm 0.09}$ \\
    MULTIFLOOR3D~\cite{bieri_houselayout3d_2025} & Point Cloud + RGB
      & $0.40_{\pm 0.10}$ & $0.38_{\pm 0.10}$
      & $0.55_{\pm 0.16}$ & $0.44_{\pm 0.15}$
      & $0.43_{\pm 0.29}$ & $0.38_{\pm 0.22}$ \\
    \midrule
    \textbf{Ours} (per floor) & RGB Only
      & $\mathbf{0.52}_{\pm 0.18}$ & $\mathbf{0.51}_{\pm 0.17}$
      & $\mathbf{0.62}_{\pm 0.17}$ & $\mathbf{0.48}_{\pm 0.11}$
      & $\mathbf{0.56}_{\pm 0.25}$ & $\mathbf{0.42}_{\pm 0.18}$ \\
    \midrule
    \textit{Ours [2D Projected]} \textcolor{gray}& RGB Only
      & \textcolor{gray}{$0.59_{\pm 0.17}$} & \textcolor{gray}{$0.58_{\pm 0.17}$}
      & \textcolor{gray}{$0.64_{\pm 0.15}$} & \textcolor{gray}{$0.52_{\pm 0.11}$}
      & \textcolor{gray}{$0.58_{\pm 0.25}$} & \textcolor{gray}{$0.45_{\pm 0.19}$} \\
    \bottomrule
  \end{tabular}
  }
\end{table*}

The 3D protocol requires a vertical extent for each predicted wall. We estimate wall heights and floor/ceiling levels from the RGB-derived geometry using robust statistics over nearby vertical surface points, without additional 3D supervision.

As shown in \cref{tab:quantitative_our_dataset}, our method achieves the highest 3D F1 across all categories while using only RGB images. For Structures, F1@0.5\,m improves from 0.40 to 0.52 over the strongest baseline. These results support vectorized floorplans as an effective intermediate representation for 3D structural reconstruction.

The 2D Projected row excludes vertical distance from matching and serves as a reference for horizontal accuracy rather than a comparison against the baselines. Its higher scores indicate that vertical localization contributes to residual 3D matching errors, which our floorplan-plane refinement does not directly address.

\begin{figure*}
    \centering
    \includegraphics[width=\textwidth]{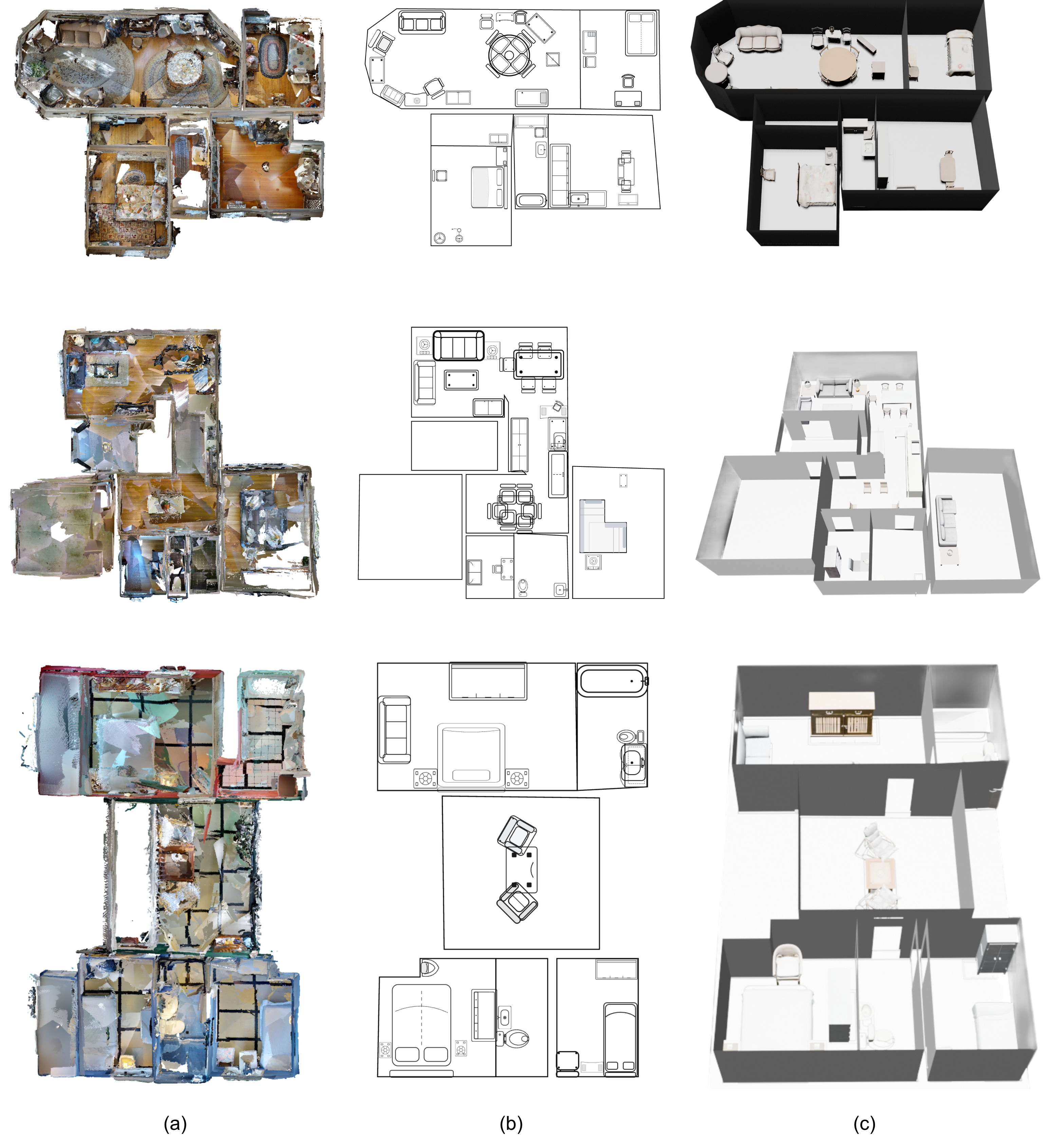}
      \caption{Qualitative results on three representative indoor scenes (rows). (a)~Top-down rendering of the RGB-derived geometry used as input. (b)~The refined floorplan, representing walls, openings, and fixtures as explicit parametric primitives, with room partitions informed by detected openings. (c)~The 3D model obtained by extruding (b) and placing fixture geometry at the recovered footprints. Across layouts of differing complexity, from compact multi-room plans to non-rectangular configurations, the refined floorplans remain clean under the noise visible in (a).}
      \label{fig:qualitative}
\end{figure*}

\cref{fig:qualitative} illustrates refined floorplans and their corresponding 3D models across scenes of varying layout complexity.

\subsection{Refinement under RGB-derived Geometry}
\label{subsec:refinement_eval}

To examine the effect of reconstructed geometry, we evaluate RoomFormer~\cite{yue_connecting_2023}, FRI-Net~\cite{xu_fri-net_2024}, and CAGE~\cite{liu_cage_2025} using both ground-truth point clouds and RGB-derived geometry, against the 2D reference described in \cref{subsubsec:datasets}. Our refinement is applied to CAGE under the same RGB-derived condition, allowing a direct comparison with its initial layout.

\begin{table}
  \caption{Effect of reconstructed geometry and the proposed refinement on floorplan accuracy. GT and RGB denote ground-truth point clouds and RGB-derived geometry, respectively. Our refinement improves Room, Corner, and Angle F1 over the initial CAGE prediction under the RGB condition.}
  \label{tab:ablation}
  \resizebox{\columnwidth}{!}{%
  \begin{tabular}{llccccccccc}
    \toprule
    \multirow{2}{*}{Method} & \multirow{2}{*}{Geometry} & \multicolumn{3}{c}{Room} & \multicolumn{3}{c}{Corner} & \multicolumn{3}{c}{Angle} \\
    \cmidrule(lr){3-5} \cmidrule(lr){6-8} \cmidrule(lr){9-11}
     & & Prec. & Rec. & F1 & Prec. & Rec. & F1 & Prec. & Rec. & F1 \\
    \midrule
    RoomFormer~\cite{yue_connecting_2023} & GT & 0.162 & 0.230 & 0.191 & 0.123 & 0.164 & 0.141 & 0.074 & 0.101 & 0.085 \\
    FRI-Net~\cite{xu_fri-net_2024} & GT & 0.432 & 0.393 & 0.411 & 0.357 & 0.271 & 0.308 & 0.299 & 0.228 & 0.259 \\
    CAGE~\cite{liu_cage_2025} & GT & 0.573 & 0.443 & 0.500 & 0.482 & 0.320 & 0.384 & 0.390 & 0.264 & 0.315 \\
    \midrule
    RoomFormer~\cite{yue_connecting_2023} & RGB & 0.294 & 0.296 & 0.295 & 0.232 & 0.217 & 0.224 & 0.160 & 0.154 & 0.157 \\
    FRI-Net~\cite{xu_fri-net_2024} & RGB & 0.492 & 0.303 & 0.375 & 0.366 & 0.199 & 0.258 & 0.308 & 0.171 & 0.220 \\
    CAGE~\cite{liu_cage_2025} & RGB & \textbf{0.567} & 0.290 & 0.384 & \textbf{0.424} & 0.216 & 0.286 & \textbf{0.359} & 0.181 & 0.240 \\
    \midrule
    \textbf{Ours} & RGB & 0.541 & \textbf{0.375} & \textbf{0.443} & 0.423 & \textbf{0.268} & \textbf{0.328} & 0.349 & \textbf{0.224} & \textbf{0.272} \\
    \bottomrule
  \end{tabular}
  }
\end{table}

As shown in \cref{tab:ablation}, CAGE exhibits a substantial decline in Room, Corner, and Angle F1 when using RGB-derived geometry. Our refinement recovers a considerable portion of this degradation, particularly in room recall, despite a modest decrease in precision. These results demonstrate that the proposed refinement improves floorplan completeness even when reconstructed wall geometry is incomplete.

\subsection{Component-wise Ablation}
\label{subsec:component-wise}

\begin{table}[t]
    \centering
    \caption{Component-wise ablation of the proposed floorplan refinement. All variants share the same initial layout, with checkmarks and crosses indicating enabled and disabled components. Both fixture-guided and opening-guided refinement improve floorplan accuracy individually, while their combination achieves the highest F1 scores.}

    \label{tab:component_ablation}
    \resizebox{\columnwidth}{!}{%
    \begin{tabular}{lccccccc}
        \toprule
        \multirow{2}{*}{Input}
        & \multicolumn{2}{c}{Refinement}
        & \multicolumn{3}{c}{Room}
        & Corner & Angle \\
        \cmidrule(lr){2-3}
        \cmidrule(lr){4-6}
        & Fixture & Opening & Prec. & Rec. & F1 & F1 & F1 \\
        \midrule
        \multirow{4}{*}{Initial Layout}
        & \xmark & \xmark & \textbf{0.567} & 0.290 & 0.384 & 0.286 & 0.240 \\
        & \cmark & \xmark & 0.549 & 0.333 & 0.414 & 0.301 & 0.247 \\
        & \xmark & \cmark & 0.552 & 0.357 & 0.433 & 0.313 & 0.257 \\
        & \cmark & \cmark & 0.541 & \textbf{0.375} & \textbf{0.443} & \textbf{0.328} & \textbf{0.272} \\
        \bottomrule
    \end{tabular}%
    }
\end{table}

We evaluate fixture-guided room proposal and opening-guided region partitioning independently using the same initial layout. As shown in \cref{tab:component_ablation}, fixture-only and opening-only refinement improve Room F1 from 0.384 to 0.414 and 0.433, respectively. Combining both achieves the highest Room F1 of 0.443, along with the best Corner F1 of 0.328 and Angle F1 of 0.272. These results demonstrate the complementary contributions of the two refinement stages.
\section{Limitations and Future Work}
\label{sec:limitation}

Although the proposed refinement improves structural accuracy, it remains dependent on upstream geometry reconstruction and segmentation-based localization of fixtures and openings. Missing or mislocalized evidence can lead to incomplete room recovery or incorrect partitions, while fixture-guided proposals approximate the space around detected furnishings rather than entire room extents. The method also cannot directly correct erroneous exterior boundaries of existing rooms, since opening-guided partitioning preserves the outer boundary of the augmented layout. Generalization across diverse indoor environments and capture conditions remains unverified, and the floor-wise formulation does not capture vertical connectivity between levels. Future work will focus on uncertainty-aware refinement of structural evidence and room boundaries, alongside cross-floor alignment and topology modeling.

\section{Conclusion}
\label{sec:conclusion}

We presented a boundary and fixture guided floorplan refinement framework for 3D indoor reconstruction from multi-view RGB observations. Rather than relying on reconstructed wall geometry alone, it exploits two complementary forms of scene evidence: fixture extents propose rooms missing from an initial layout, while architectural openings separate regions that merge several rooms into one. The resulting vectorized floorplan can be directly converted into a compact and editable 3D model. On HouseLayout3D it improves 3D structural accuracy over representative baselines and recovers a substantial part of the degradation introduced by RGB-derived geometry.

{
    \small
    \bibliographystyle{ieeenat_fullname}
    \bibliography{main}
}

\clearpage
\maketitlesupplementary
\appendix

\section{Point Cloud Preprocessing for Floorplan Reconstruction}
\label{sec:supp_preprocess}

Recent point-cloud-based floorplan reconstruction methods, including RoomFormer~\cite{yue_connecting_2023}, FRI-Net~\cite{xu_fri-net_2024}, and CAGE~\cite{liu_cage_2025}, represent 3D scene observations as top-down images for floorplan prediction. RoomFormer and CAGE use point-density maps obtained by projecting point clouds onto the floorplan plane, where each cell records the number of projected points. FRI-Net additionally estimates a wall-height map and integrates it with the density map to construct its input image, incorporating vertical structural information that may be lost during projection.

The pretrained CAGE checkpoint used in our pipeline is trained on Structured3D~\cite{Structured3D}, with input representations derived from synthetic scene geometry. In contrast, our structural point clouds are reconstructed from multi-view RGB observations of real indoor environments. Their spatial distributions are often uneven, with sparse coverage in textureless or occluded regions and residual nonstructural points caused by imperfect reconstruction and semantic filtering. Consequently, a density map alone may provide incomplete evidence for architectural walls. To address this input mismatch, we incorporate height-based structural cues into the top-down representation while retaining the single-channel input format required by the pretrained backbone. This preprocessing adapts the input representation without modifying or retraining the floorplan reconstruction network and is separate from the proposed refinement method.

The density map is constructed by accumulating the structural points obtained in the input preparation stage into a top-down grid. To incorporate height information, we select points within the estimated floor-to-ceiling range whose local surface normals are approximately orthogonal to the gravity axis. The vertical range restricts the analysis to the interior space, while the normal-based selection suppresses horizontal surfaces, including floors, ceilings, and horizontal furniture surfaces. This selection emphasizes vertically oriented surfaces that are informative for reconstructing architectural walls, although some nonstructural surfaces may remain.

The floor elevation is estimated for each processed level as the dominant mode in the lower range of the vertical-coordinate histogram, providing a consistent height reference. The selected points are projected into the same top-down grid to construct a height-informed map. Both the density and height-informed maps are independently normalized to $[0,1]$ and combined with equal weights into a single grayscale image, which is supplied to the pretrained floorplan reconstruction backbone.
\section{Sensitivity of the Partition to the Separator Extension}
\label{sec:supp_lambda}

The refinement parameters are fixed across all scenes, but the separator extension length $\lambda$ plays a distinct role. Rather than serving as a numerical tolerance, $\lambda$ specifies how far an opening-derived wall separator is assumed to extend beyond each end of the detected opening. It therefore encodes a modeling assumption about the continuity of indoor walls. This section examines how the resulting room partition depends on this assumption.

\cref{tab:supp_lambda} reports the sensitivity to $\lambda$ using the floorplan evaluation setting of the main paper. The row at $\lambda = 1.75$\,m reproduces the result of the complete refinement pipeline. The setting $\lambda = 0$ disables only the extension of opening centerlines, which are still supplied to the triangulation at their detected lengths. It is therefore neither the initial layout nor a configuration without opening-guided refinement. Even at $\lambda = 0$, the layout undergoes constrained triangulation, connected-component grouping, polygon simplification, and minimum-area filtering, which can modify the output relative to the initial layout.

\begin{table}[t]
  \caption{Sensitivity of the refinement to the separator extension $\lambda$, evaluated in the floorplan plane over 33 floors under the evaluation protocol of the main paper. The row at $\lambda = 1.75$\,m corresponds to the reported result.}
  \label{tab:supp_lambda}
  \centering
  \resizebox{\columnwidth}{!}{%
  \begin{tabular}{lccccccccc}
    \toprule
    \multirow{2}{*}{$\lambda$ (m)} & \multicolumn{3}{c}{Room} & \multicolumn{3}{c}{Corner} & \multicolumn{3}{c}{Angle} \\
    \cmidrule(lr){2-4} \cmidrule(lr){5-7} \cmidrule(lr){8-10}
     & Prec. & Rec. & F1 & Prec. & Rec. & F1 & Prec. & Rec. & F1 \\
    \midrule
    0.00 & 0.511 & 0.293 & 0.376 & 0.399 & 0.220 & 0.287 & 0.343 & 0.196 & 0.250 \\
    0.50 & 0.497 & 0.296 & 0.374 & 0.395 & 0.226 & 0.289 & 0.338 & 0.199 & 0.251 \\
    1.00 & 0.497 & 0.323 & 0.393 & 0.407 & 0.239 & 0.303 & 0.346 & 0.209 & 0.261 \\
    1.50 & 0.519 & 0.359 & 0.424 & 0.415 & 0.260 & 0.320 & 0.350 & 0.223 & 0.272 \\
    \textbf{1.75} & \textbf{0.541} & \textbf{0.375} & \textbf{0.443} & \textbf{0.423} & \textbf{0.268} & \textbf{0.328} & \textbf{0.349} & \textbf{0.224} & \textbf{0.272} \\
    2.00 & 0.502 & 0.368 & 0.424 & 0.403 & 0.258 & 0.314 & 0.333 & 0.217 & 0.261 \\
    2.50 & 0.476 & 0.390 & 0.426 & 0.380 & 0.258 & 0.304 & 0.312 & 0.214 & 0.251 \\
    3.00 & 0.440 & 0.399 & 0.414 & 0.360 & 0.257 & 0.295 & 0.294 & 0.210 & 0.241 \\
    \bottomrule
  \end{tabular}
  }
\end{table}

The results show that moderate separator extensions improve floorplan accuracy. Room and Corner F1 reach their maxima at $\lambda = 1.75$\,m, while Angle F1 reaches the same maximum at $\lambda = 1.5$\,m and $1.75$\,m. Beyond this range, all three F1 metrics remain below their peak values, although small non-monotonic variations occur. These results support the selected extension length as a balance between recovering missing room boundaries and avoiding excessive partitioning.

The observed trends are consistent with two competing effects. With short extensions, separators may terminate before crossing a predicted region, leaving connected paths around their endpoints and preventing the region from splitting. Increasing $\lambda$ allows more separators to span the missing wall regions and recover room divisions. However, overly long separators may cross regions beyond their intended walls and introduce spurious partitions. At larger extension lengths, Room Recall remains relatively high while Room Precision decreases, consistent with over-partitioning. The decline in Corner and Angle F1 further indicates that excessive extensions can reduce the accuracy of the resulting room geometry.
\section{Refinement Parameters}
\label{sec:supp_params}

\cref{tab:supp_params} summarizes the parameters used in the proposed refinement. All parameter values are fixed across scenes without per-scene tuning. Distance and area thresholds are defined in the metric scale recovered by the multi-view geometry stage, while angular thresholds and the overlap ratio are specified separately. The main paper reports $\varepsilon$, $m$, $\lambda$, and $A_{\mathrm{split}}$, which directly govern fixture grouping, room proposal generation, and region partitioning. The remaining parameters control geometric filtering and post-processing. Among these parameters, the separator extension length $\lambda$ is examined through the sensitivity analysis in \cref{sec:supp_lambda}.

\begin{table*}[t]
  \caption{Parameters used in the proposed floorplan refinement. All values are fixed across scenes in the reported configuration. Parameters are grouped by their roles in fixture-guided room proposal, opening-guided region partitioning, and shared post-processing.}
  \label{tab:supp_params}
  \centering
  \begin{tabular}{llc}
    \toprule
    Symbol & Role & Value \\
    \midrule
    \multicolumn{3}{l}{\emph{Fixture-guided room proposal}} \\
    $\tau_{\mathrm{in}}$ & Margin for calling a fixture uncovered & $0.20$\,m \\
    $\varepsilon$ & Radius of the fixture proximity graph & $1.5$\,m \\
    $\rho$ & Search radius for the orienting wall edge & $1.5$\,m \\
    $m$ & Clearance added around a fixture group & $0.5$\,m \\
    $\delta$ & Gap left between a proposal and existing rooms & $0.10$\,m \\
    $A_{\mathrm{prop}}$ & Minimum area of an accepted proposal & $1.5$\,m$^2$ \\
    \midrule
    \multicolumn{3}{l}{\emph{Opening-guided region partition}} \\
    $\lambda$ & Separator extension per side & $1.75$\,m \\
    -- & Endpoint snapping radius & $0.2$\,m \\
    -- & Collinear merge tolerance (angle / offset) & $5^{\circ}$ / $0.15$\,m \\
    $\theta_{w}$ & Wall-edge angular tolerance & $5^{\circ}$ \\
    $d_{w}$ & Wall-edge perpendicular tolerance & $0.15$\,m \\
    $\sigma$ & Wall-edge minimum projected overlap ratio & $0.30$ \\
    $A_{\mathrm{split}}$ & Minimum area for a component to become a room & $2.0$\,m$^2$ \\
    $A_{\mathrm{out}}$ & Minimum area of an emitted polygon & $1.5$\,m$^2$ \\
    \midrule
    \multicolumn{3}{l}{\emph{Shared post-processing}} \\
    -- & Polygon simplification tolerance & $0.10$\,m \\
    \bottomrule
  \end{tabular}
\end{table*}

Several parameters reflect geometric assumptions about indoor layouts. The clearance $m$ approximates the free space surrounding a fixture group, while $\delta$ maintains a gap between proposed rooms and existing regions, accounting for the thickness of interior partitions. The separator extension $\lambda$ determines how far an opening-derived wall is assumed to continue and is analyzed separately in \cref{sec:supp_lambda}.

The area thresholds serve distinct purposes. $A_{\mathrm{prop}}$ rejects small fixture-guided proposals, $A_{\mathrm{split}}$ determines whether a separated component becomes an independent room, and $A_{\mathrm{out}}$ filters small polygons from the final output. Together, these thresholds prevent small geometric fragments from being retained as valid room regions.

The wall-edge angular tolerance $\theta_w$ and the collinear merge angle are both set to $5^\circ$, since they measure directional consistency at different stages of separator construction and wall-edge identification. Similarly, the wall-edge perpendicular tolerance $d_w$ and the collinear merge offset are both set to $0.15$\,m, providing consistent distance thresholds for identifying segments associated with the same supporting wall line.

\section{Vector Icon Generation}
\label{sec:supp_icon}

This section describes the optional fixture modeling and vector icon generation process. It is used for visualization and does not affect the quantitative results reported in the main paper. When this step is omitted, the refinement still produces a valid vectorized floorplan with category-generic icons.

For each detected fixture, we select a representative keyframe based on the projected area of its 3D bounding box in the input images. The frame with the largest image-space projection is selected as a proxy for observation quality. Using the selected frame and its corresponding fixture region, we reconstruct the object geometry with the image-to-3D model SAM 3D~\cite{team_sam_2025}. The reconstructed geometry can also be instantiated at the recovered footprint in the 3D scene, allowing a single object reconstruction to support both icon generation and 3D visualization.

The reconstructed object geometry is rendered into orthographic top and side views for icon generation. Although floorplans conventionally use top-down representations, a top view alone may not distinguish objects with similar footprints. The side view provides complementary shape information, such as backrests and vertical structures, that helps identify the object category. Using both views therefore provides additional cues for generating recognizable symbolic icons.

Given these views, we query a vision-language model with the fixed prompt shown in \cref{fig:prompt}. The model identifies the object category from a predefined candidate list, unless a category hint is provided, and generates a top-view SVG icon following the standardized template instructions in the prompt. Limited variations, such as circular or rectangular layouts, are permitted when appropriate for the category. The prompt explicitly prohibits tracing the input silhouettes or reproducing their exact dimensions, encouraging consistent symbolic representations rather than instance-specific geometric outlines.

\begin{figure*}[t]
    \centering
    \includegraphics[width=\textwidth]{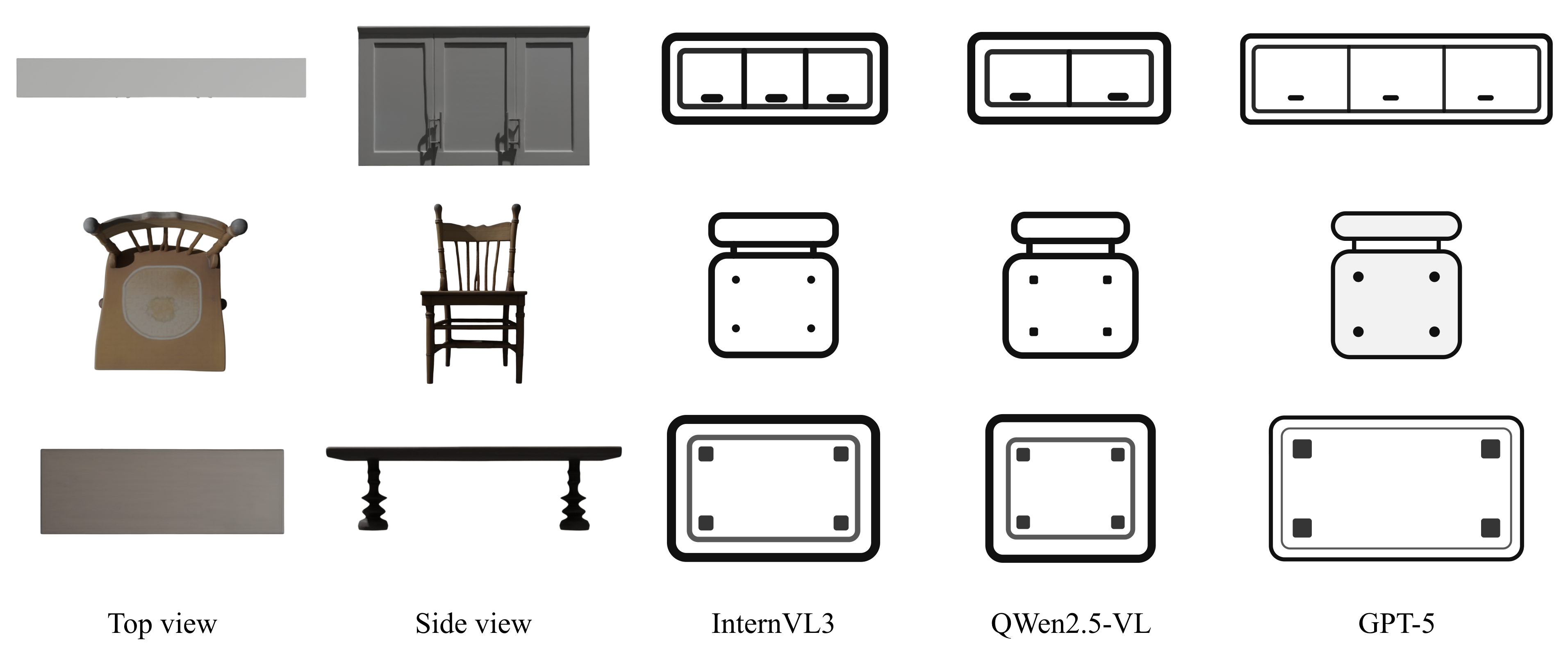}
    \caption{Qualitative comparison of vector icons generated by different vision-language models using the same prompt. Each row shows two orthographic views of a reconstructed fixture followed by the generated icons. The illustrated examples show consistent category identification and similar standardized icon structures, with minor variations in details.}
    \label{fig:icon_models}
\end{figure*}

The icons in the main paper were generated using GPT-5~\cite{singh_openai_2025}. \cref{fig:icon_models} presents qualitative examples generated with the same prompt using InternVL3~\cite{zhu2025internvl3exploringadvancedtraining} and Qwen2.5-VL~\cite{bai2025qwen25vltechnicalreport}. Across the illustrated examples, the models produce recognizable icons with consistent category identification and similar template structures. Minor differences, such as the number of partition lines in a cabinet icon, remain within the permitted variations. These examples illustrate the applicability of the template-guided approach across different vision-language models without requiring identical icon outputs.

\begin{figure*}[t]
    \centering
    \begin{tcolorbox}[
    width=0.8\textwidth,
    colback=white,
    colframe=black!70,
    colbacktitle=red!20!white,
    fonttitle=\bfseries,
    boxrule=0.7pt,
    left=1.5mm,
    right=1.5mm,
    top=1mm,
    bottom=1mm]
    
    \footnotesize
    
    \textbf{Task Description.}\\
    {\fontsize{8}{9.5}\selectfont
    You are given two images of the same object: a side view and a top view.
    Your goal is to generate a standardized \textbf{top-view vector icon} representing the object's \emph{furniture/fixture category}.
    The input images are used only for category identification and \textbf{must NOT be directly traced or copied}.}
    
    \medskip
    
    \textbf{Input.}
    {\fontsize{8}{9.5}\selectfont
    \setlength{\baselineskip}{10pt}
    \begin{itemize}[leftmargin=5mm, itemsep=0pt, topsep=0pt]
    \item Image 1: Object side view
    \item Image 2: Object top view
    \end{itemize}}
    
    \medskip
    
    \textbf{[IMPORTANT]}\\
    {\fontsize{8}{9.5}\selectfont 
    The input images are for \textbf{category classification only}.  
    Do \textbf{NOT} trace, vectorize, or copy the outline as-is.
    Do \textbf{NOT} estimate exact object dimensions from the images.
    Icons must follow a \textbf{standardized template} so that objects belonging to the same category produce nearly identical icons.}
    
    \medskip
    
    \textbf{Step 1: Category Classification}\\
    {\fontsize{8}{9.5}\selectfont
    Classify the object into \textbf{exactly one category} from the candidate list below.
    This step is an internal decision and should not appear in the output.
    If \texttt{class\_hint} is provided, skip classification and directly use the provided category
    (\texttt{UNKNOWN} if there is an obvious conflict).}
    
    \medskip
    
    \textbf{Step 2: Icon Generation}\\
    {\fontsize{8}{9.5}\selectfont
    Generate a top-view SVG icon using the \textbf{standard template of the selected category}.
    Even within the same category, you must distinguish between
    \textbf{circular and rectangular layouts} when applicable.}
    
    \medskip
    
    \textbf{[Category Candidates]}
    
    {\scriptsize\ttfamily\raggedright
    CHAIR, SOFA, BED, TABLE, DESK, CABINET, WARDROBE, BOOKSHELF, SHELF, SHOE\_RACK,\\
    RACK, BOX, CRATE, CONTAINER, TV, TV\_STAND, PICTURE, POSTER, PAINTING, PLANT,\\
    PLANT\_POT, COAT\_HANGER, LIGHT\_SWITCH, TABLE\_LAMP, TRASH\_CAN, WINDOW, DOOR,\\
    MICROWAVE, SINK, TOILET, BATHTUB, STOVE, FRIDGE, WASHER, UNKNOWN\par
    }
    
    \medskip
    
    \textbf{[Standard Icon Templates]}
    
    {\fontsize{8}{9.5}\selectfont
    \begin{itemize}[leftmargin=4mm, itemsep=0pt, topsep=0pt]
    
    \setlength{\baselineskip}{10pt}
    
    \item \textbf{CHAIR:}
    Seat (rect/circle) with a backrest panel.
    Legs, wheels, and armrests are omitted or simplified.
    
    \item \textbf{SOFA:}
    Long rectangular seat with a backrest and optional armrests.
    
    \item \textbf{BED:}
    Rectangular mattress with a headboard and optional pillows.
    
    \item \textbf{TABLE:}
    Only the tabletop outline (rectangular or circular).
    Legs omitted.
    
    \item \textbf{DESK:}
    Table template with an optional drawer/panel hint.
    
    \item \textbf{CABINET / WARDROBE / TV\_STAND / BOOKSHELF:}
    Rectangular outline with 1–3 vertical partition lines.
    
    \item \textbf{SINK:}
    Outline with basin (circle/oval) and a drain dot.
    
    \item \textbf{TOILET:}
    Simplified symbolic toilet silhouette.
    
    \item \textbf{BATHTUB:}
    Rounded rectangle with a single inner line.
    
    \item \textbf{FRIDGE:}
    Rectangular outline with one door split line.
    
    \item \textbf{UNKNOWN:}
    Rounded rectangle with a diagonal inner line.
    
    \end{itemize}}
    
    \medskip
    
    \textbf{Output Format}
    
    {\fontsize{8}{9.5}\selectfont
    \begin{itemize}[leftmargin=5mm,itemsep=0pt, topsep=0pt]
    \item Output must be \textbf{only a single} \texttt{<svg>...</svg>} element.
    \item No explanations or category names.
    \item The SVG must include \texttt{viewBox="0 0 100 100"}.
    \item Transparent background and stroke-based graphics.
    \item Avoid unnecessary details or decorations.
    \end{itemize}}
    \end{tcolorbox}
    \vspace{-6pt}
    \caption{Instruction prompt for template-guided vector icon generation from orthographic views of reconstructed fixtures.}
    \label{fig:prompt}
\end{figure*}

\end{document}